\documentclass{article}

\usepackage{microtype}
\usepackage{graphicx}
\usepackage{booktabs}
\usepackage{array}
\usepackage{hyperref}

\usepackage{etoolbox}
\usepackage[preprint]{icml2027}

\usepackage{amsmath}
\usepackage{amssymb}
\usepackage{amsthm}
\newtheorem{theorem}{Theorem}
\newtheorem{proposition}{Proposition}

\icmltitlerunning{Distill, Then Backtest: Evaluating Time Series Foundation Models on Years They May Have Seen}

\renewcommand{\today}{December 31, 2026}
\makeatletter
\AtBeginDocument{%
  \hypersetup{pdfsubject={Preprint}}%
  \def\icmlcorrespondingauthor@text{}%
  \patchcmd{\printAffiliationsAndNotice}{{ }Correspondence to: \icmlcorrespondingauthor@text.}{}{}{\errmessage{Unexpected preprint notice}}%
}
\makeatother

\begin{document}

\twocolumn[
\icmltitle{Distill, Then Backtest: Evaluating Time Series Foundation Models\texorpdfstring{\\}{ }on Years They May Have Seen}

\begin{icmlauthorlist}
\icmlauthor{Zhiyan Wang}{ind}
\icmlauthor{Xinyi Xu}{ind}
\end{icmlauthorlist}

\icmlaffiliation{ind}{Independent Researcher}

\icmlkeywords{evaluation, backtesting, data contamination, foundation models, time series forecasting, distillation}

\vskip 0.3in
]

\printAffiliationsAndNotice{}

\begin{abstract}
A time series foundation model may have seen the years used to evaluate it, yet the short window after its cutoff can give a misleading picture of long-run performance. We learn the model's behavior from its forecasts on that window and on historical contexts \emph{read backwards in time}. \emph{Distill, then backtest} trains a student on these answers, backtests it over decades and corrects the estimate by the score gap between model and student in the window. A bound for a fixed student relates evaluation error to imitation error and the student's capacity to fit the record, motivating two students, a network for precision and a linear map for resistance to hindsight. In registered tests with eight pretrained models across three domains, the network reduces the squared error of estimated performance gaps by 74 to 97\% relative to a one-year window, with empirical coverage of 94.9 to 100\% for nominal 95\% intervals. When models are trained or tuned on the test years, their own backtests get up to 90\% of comparisons wrong, while the linear student meets the coverage and sign criteria in 9 of 10 registered domain tests.
\end{abstract}

\section{Introduction}
\label{sec:intro}

Forecasters are pretrained now. One network is trained on millions of series, used on new ones without fitting, and compared with models that are fitted to the task. These networks bring the foundation model paradigm \citep{bommasani2021} to time series. Here it means any forecaster that is pretrained and then applied to new series with no further training, whatever its size; we also say \emph{pretrained forecaster}. For the fitted models there is an old and good test: refit them on the past of each year, forecast the year, and average over decades. For a pretrained model, the same backtest measures out-of-sample performance only if the evaluation outcomes were unseen. In practice it is often hard to establish which years and related series entered pretraining \citep{meyer2025leakage,tsfmaudit,laternotnew}. What is left are the days after its cutoff, a few months or a year, and live benchmarks that wait for more \citep{tsarena,livehouse}.

One clean year is honest and says little. A cold winter, a price crisis or a drought hits all series of a region at once and favors one kind of model, so a year is closer to one draw than to 365. Across our four development domains the root mean squared error of the one-year estimate is 26\% to 125\% of the root mean squared gap to a baseline. By the time a long post-release record is available, newer models may have replaced the one under study.

\begin{figure*}[t]
\centering
\includegraphics[width=\textwidth]{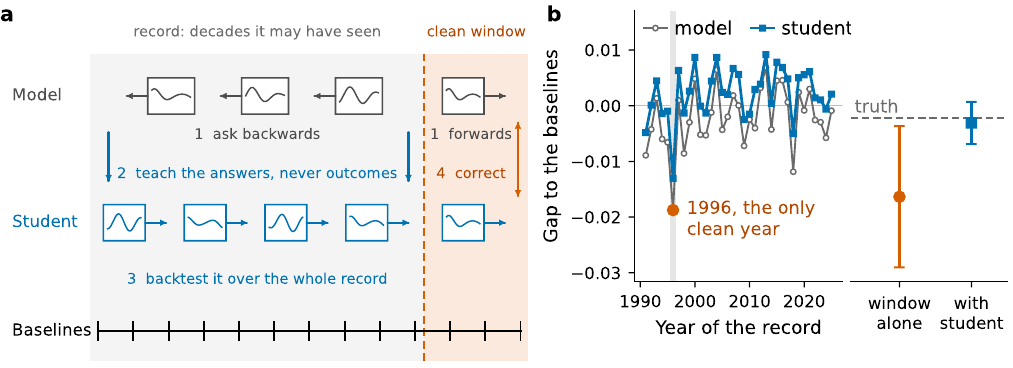}
\caption{\textbf{(a) Distill, then backtest.} Arrows give the direction of the forecast. Queries outside the window reverse the order of the context. \textbf{(b) One clean year against 35.} Gap of a pretrained forecaster (TTM-r2) to the mean of 16 baselines on river flow, year by year. Suppose that only 1996 is clean; we show this year because it was the model's worst. The student was taught the model's answers of 1996 and of all years read backwards, and no outcomes, and it has its good and bad years with the model (correlation .96). Right: the gap over all years as judged from the days of 1996, with 95\% intervals, by the window alone and with the student; dashed: the truth.}
\label{fig:idea}
\end{figure*}

We propose to separate two things that a backtest mixes. It runs \emph{the model} through the past, but all it needs is a forecaster that \emph{behaves} like the model on fresh outcomes. Behavior is a function from contexts to forecasts, and it is observed without noise. A year of a benchmark holds one noisy score a day, but a hundred thousand exact answers. So we learn it (Figure~\ref{fig:idea}):

\textbf{Ask} the model in two directions, forwards in the clean window, and backwards about the past. A context of 1998 that is read last day first has the levels, seasons and shocks of 1998, but what follows on it is the day before it began. \textbf{Imitate:} teach a small student the answers; outcomes play no part. \textbf{Backtest the student} on the whole record, forwards. \textbf{Correct} by the gap that is left between the two in the window. \textbf{Price the error} with students that were taught less. And do it \textbf{twice}, with a student that imitates closely and with one with less capacity to carry memorized information.

The two students serve different purposes. Close imitation reduces the noise of a short evaluation. The linear student gives a second reading against which we can check a model's own backtest. For six released models on three domains, all 18 backtests fall within both students' interval summaries (Section~\ref{sec:use}).

\textbf{Contributions.} Our algorithm turns the short clean window of a pretrained forecaster into a backtest of decades with an error bar. It requires query access to the model and a clean window, but no model weights or training corpus.

\textbf{A theorem} bounds the error for a fixed student in terms of the distance of the student to the model, plus the hindsight that the student can hold. It requires no model of how the teacher memorizes outcomes. The window test and the backtest are its two extreme cases, and neither is good at both terms.

\textbf{Registered tests} cover eight models with up to a billion parameters, three domains held out during development of the network procedure, and models that we taught the test years ourselves. All tests that we registered are listed, also those that failed (Table~\ref{tab:all}).

\textbf{Resources.} Our implementation supports annual evaluation of a callable forecaster. It computes baseline scores in seven domains over records of up to 35 years, trains models with planted hindsight and reproduces the main comparisons from saved estimates.

\section{Related Work}
\label{sec:related}

\textbf{Hindsight in pretrained models.} Overlap between pretraining and evaluation data is documented for time series \citep{meyer2025leakage}, prompting membership audits \citep{tsfmaudit} and new evaluation designs for electricity prices \citep{epfcontam}. A later test period can still favor a familiar domain \citep{laternotnew}. The effect on measured skill varies. On one auditable benchmark the membership gap was small \citep{contamhelp}, and in a financial forecasting study later training vintages often increased error \citep{futurepays}. Similar concerns arise for language models forecasting events or markets \citep{pitfalls,lookahead,fakedate}. Approaches include training with annual cutoffs \citep{datedgpt}, changing decoding \citep{fincad}, filtering evidence by date \citep{timespec}, removing the component associated with recall \citep{recallresid}, and replaying frozen information sets or collecting live forecasts \citep{hindcast,tsarena,karger2024forecastbench}. We use the frozen model's answers to evaluate it over a long record without asking it to predict historical outcomes in the forward direction outside the window.

\textbf{Borrowing strength in evaluation.} Prediction-powered inference combines labeled observations with model predictions \citep{ppi2023,crossppi,autoeval}. Control variates use related measurements to reduce variance \citep{cuped2013}. A score surrogate can be learned and cross-fitted \citep{x4val}, and historical evaluations can improve the precision of new ones \citep{ruan2026hero,fisch2026collabeval}. Our estimate has the form of theirs. We learn the forecast function itself. Each day supplies many training pairs even when it contributes only one daily score. Our own earlier method, \emph{anchored evaluation}, borrows from a fixed set of baselines (Appendix~\ref{app:anchored}); it and learned outcomes are among the rivals in Table~\ref{tab:rivals}.

\textbf{Distillation.} Small models can imitate large ones \citep{compression,hinton2015}, also in forecasting \citep{cerqueira2021}, and transparent students are used to explain or audit black boxes \citep{bastani,distillcompare}. Here the student is an instrument of measurement: it does not have to be good or readable, it has to err on the same days as the model. Students pass on some of what their teachers have memorized \citep{jagielski2023}, although distilled language models can memorize less than conventionally fine-tuned ones \citep{borkar2026}, and distillation has been used to protect training data \citep{shejwalkar2021}. Our approach combines reverse-time queries with a corrected backtest of the imitator.

\textbf{Comparing forecasts.} Tests of predictive ability \citep{dieboldmariano1995,giacominiwhite2006} compare expected losses, whose differences can vary over time \citep{giacominirossi2010}. Funds with a short track record are judged with the help of assets with a long one \citep{stambaugh1997,pastorstambaugh2002}, which is anchoring in our terms. A companion paper \citep{wangxu2026left} asks the opposite question: not how good a finished model is, but how good a learner will become with more data. It uses artificial tasks matched in difficulty to a pilot sample. Here we imitate the forecasts of a fixed model.

\section{A Student in the Model's Place}
\label{sec:method}

\textbf{Setting.} A forecaster $f$ maps the context $x$ of a series, its past values up to an origin day, to forecasts of the next days. It is given, frozen and pretrained, and may have learned anything that happened before its cutoff. On day $t$ a place (a region, a market) has many series, and $s_t(g)$ is the score of forecaster $g$ on that day: minus the mean absolute error over its series. The \emph{record} $R$ holds decades of days; the \emph{window} $W$ holds the few days after the cutoff. For a baseline $b$ that can be refitted on its own past, $s_t(b)$ is clean on every day of $R$. We want the lasting gap $\theta=s(f)-s(b)$, where $s(g)$ is the mean score of $g$ in the long run, over years like those of the record, on fresh outcomes for the frozen $f$. The backtest $\overline{s(f)-s(b)}_R$ is long and may be contaminated; the window test $\frac1{|W|}\sum_{t\in W}(s_t(f)-s_t(b))$ is clean and short.

\textbf{The reference gap in our experiments} averages the model's yearly gaps over the record, with years weighted equally. A separate program obtains the forecasts. In the historical tests we use a short window as if it were clean. If pretraining overlaps the record, the reference can differ from the gap on fresh outcomes, which can favor either estimator. We therefore report Toto-2.0 separately. Its authors report using only internal telemetry and synthetic data \citep{khwaja2026toto}.

\textbf{What can be asked.} A year holds only 365 scores, all noisy, and they share a winter, a price level, a drought. But an \emph{answer} of $f$ is not a noisy label: ask again and it is the same. So the map $x\mapsto f(x)$ can be learned far better than its score can be measured, and this map is all that one needs from $f$ in the other years. The question is on which contexts $f$ may be asked. We use two kinds.

\emph{Forwards, in the window.} Its days lie after the cutoff. These questions show how $f$ behaves on real contexts, but only on those of one year.

\emph{Backwards, anywhere in the past.} Take the context of a past day and read it last day first. The answer continues it to the day \emph{before} the context began. This changes the prediction target while preserving much of the historical variation. Yet the context has the levels, seasons and shocks of its time. Time has an arrow (rivers rise fast and fall slowly), so half of the contexts are also turned upside down, after which a sharp rise with a slow fall is one again.

\begin{algorithm}[t]
\caption{Distill, then backtest}
\label{alg:main}
\begin{algorithmic}[1]
\REQUIRE pretrained $f$; clean window $W$; record $R$ with outcomes; baselines $b$ with clean scores on $R$
\STATE \textbf{What to hold out.} If the question is about \emph{one place}: a quarter of the \textbf{series} of every place. If it is about \emph{the mean of many places}: one of four folds of \textbf{places}.
\STATE \textbf{Ask.} $A_{\rightarrow}\leftarrow\{(x,f(x))\}$ for contexts $x$ of $W$; $A_{\leftarrow}\leftarrow\{(\bar x,f(\bar x))\}$ for contexts $\bar x$ drawn from all of $R$ and \emph{reversed in time}, half of them also flipped
\STATE \textbf{Imitate, twice.} Train a small network $N$ and a linear map $L$ on $A_{\rightarrow}\cup A_{\leftarrow}$ with squared error; only teacher forecasts serve as targets. Train both four times more, each time without one of the quarters of line 1 in $A_{\rightarrow}$: $N_1,\dots,N_4$ and $L_1,\dots,L_4$
\STATE \textbf{Backtest and correct.} Write $D_t=s_t(N)-s_t(L)$ and $D_{-,t}=s_t(N_-)-s_t(L_-)$, using the held-out student for each window series. Let $A_j$ be the mean of $D_t$ in year $j$ over the same season as $W$ (a full year for annual windows).
\STATE $\hat\theta_N\leftarrow\overline{s(N)-s(b)}_R+\overline{s(f)-s(N_-)}_W$
\STATE $\hat\theta_L\leftarrow\hat\theta_N-\mathrm{mean}_j A_j+\overline{D_-}_W$
\STATE \textbf{Error.} Use $B$ window-length blocks for $N$ and $J$ year matches for $L$. For $N_5=L$, let $V_k$ be the sample variance of block means of $s_t(N)-s_t(N_k)$ and $d_k$ the mean squared distance between their forecasts in $W$.
\STATE $v_N\leftarrow \dfrac{\sum_{k=1}^5 V_k}{\sum_{k=1}^5 d_k}\,\overline{(f-N_-)^2}_W$
\STATE $v_L\leftarrow v_N+(1+1/J)\,\mathrm{Var}_j(A_j)$
\STATE \textbf{return} $\hat\theta_S\pm t_{.975,\nu_S}\sqrt{v_S}$ for $S=N,L$, with $\nu_N=B-1$ and $\nu_L=J-1$.
\end{algorithmic}
\end{algorithm}

\textbf{The students.} They see the context as such models do, minus its mean and over its standard deviation: the last 64 days one by one and ever longer means further back, 75 numbers for a context of 90 days and 94 for one of 512. $L$ maps these inputs to all horizons by weighted ridge regression. $N$ adds to it a network with two hidden layers of 256 units. To train $N$ takes about a minute on one core (Appendix~\ref{app:settings}).

\textbf{The estimate} for the network ($S=N$), and for either student with a full-year window, replaces the noisy window test by the long record of the student and the short record of what the student misses:
\begin{equation}
\hat\theta=\underbrace{\overline{s(S)-s(b)}_R}_{\text{decades}}+\underbrace{\overline{s(f)-s(S_{-})}_W}_{\text{window, small}} .
\label{eq:twin}
\end{equation}
It is a control variate whose surrogate is \emph{made for this model}. The correction should represent the same places, weekdays and seasons as the record. For short windows we compare $N$ and $L$ over matching days of the year (Algorithm~\ref{alg:main}).

\textbf{Why series or places, not days.} The correction requires an out-of-fold prediction for each window series. Holding out blocks of days performs worse on average in our comparison (Appendix~\ref{app:settings}), for a reason that is not special to us: the context of a later day \emph{contains the outcomes} of the days that were left out, and $f$'s answer to it reacts to them. So the students leave out series over the whole window. For the mean of many places this is not enough, because places move together and a student that has seen a part of each has seen too much; there whole places are left out. This rule matters: with series held out, the intervals for the mean of the solar regions held in only 68\% of the cases in the first registered test and in 44\% with the large models; holding out places raised coverage to 96.7\% on the same large-model windows (Table~\ref{tab:places}).

\textbf{The error bar.} The gap $s(f)-s(N)$ may be larger in some years than in the window, and the days of one window cannot tell how much a year differs from other years. But the same question can be answered for pairs of forecasters that are both free to run through the record. We make such pairs: the partial students and $L$ know less of $f$ than $N$ does, as $N$ knows less than $f$. We pool their block variances and divide by the sum of their squared forecast distances to $N$. Each partial student is compared on the window rows it held out, or all rows of a place if it held out none there. We multiply this ratio by the held-out squared distance from $N_-$ to $f$. For $L$ we add the estimated variability of the season-matched lead of $N$ over $L$. We assess coverage empirically.

\subsection{What Can Go Wrong, and by How Much}
\label{sec:theory}

Use negative absolute error as the score and write $\|g-h\|_W$ for the mean absolute distance of two forecasters over the contexts of the window. First, what the two kinds of questions are for.

\begin{proposition}[Blind to memory]
\label{prop:hindsight}
Let $f=f^{\circ}+m$, where $f^{\circ}$ is what the model would answer without its memory $m$ of how the past went on. If $m$ vanishes on the contexts that are asked about, Algorithm~\ref{alg:main} returns for $f$ the same estimate and the same interval as for $f^{\circ}$, whatever $m$ is on the past.
\end{proposition}

This covers a lookup table when no query matches a stored key. But a smooth function that was fitted to the past carries some of it in its coefficients, and shows it wherever it is asked. Then $m$ does not vanish, and a student that learns the function learns this too. It cannot, however, take along more than it can hold. Let $\mathcal{C}$ be the set of functions that the student can become, and let
\begin{equation}
o(g)=\overline{s(g)-s(b)}_R-\bigl(s(g)-s(b)\bigr)
\label{eq:optimism}
\end{equation}
be the \emph{optimism} of the record about $g$: the gap that a backtest of $g$ shows, minus the lasting one.

\begin{theorem}[Distance and capacity]
\label{thm:main}
Fix the record, a model $f$ that may depend on it arbitrarily, and a student $S\in\mathcal C$ used on both sides of \eqref{eq:twin}. Assume finite second moments and a window whose mean score difference for $f$ and $S$ is conditionally unbiased for $s(f)-s(S)$ given these fixed objects. Then
\begin{equation}
\mathbb{E}_W\bigl(\hat\theta-\theta\bigr)^2\;\le\;\underbrace{\mathbb{E}_W\|f-S\|_W^2}_{\text{distance to the model}}+\underbrace{\sup_{g\in\mathcal{C}}o(g)^2}_{\text{hindsight it can hold}} .
\label{eq:main}
\end{equation}
For linear maps of $p$ inputs with coefficient norm at most $\Lambda$, $n$ i.i.d.\ record days, $\mathbb E\|x\|^2\le p$ and fixed baseline $b$ of finite RMS norm $\|b\|$, we have $\mathbb{E}\sup_{g\in\mathcal{C}}|o(g)|\le(4\Lambda\sqrt p+\|b\|)/\sqrt n$. If $S$ is independent of the record, $\mathbb E\,o(S)=0$ in this setting.
\end{theorem}

The proof is in Appendix~\ref{app:proofs}. The capacity term depends on the student class even when the teacher has seen the entire record. For the fitted network the correction uses $S_-$ rather than $S$. The appendix gives the corresponding error decomposition.

\textbf{Two old tests at the two ends.} Take $S=b$, and \eqref{eq:twin} is the window test: no hindsight, and a distance as large as that between the model and a baseline. Take $S=f$, and it is the backtest: no distance, and the full $o(f)$. A student stands between, and as it grows it moves from the first end to the second. A good student is therefore not one that forecasts well, but one that \emph{says the same}; and a safe one is one that can hold little.

\textbf{Why two students.} In our experiments larger students imitate more closely but can inherit more hindsight (Section~\ref{sec:leak}). The network gives a precise estimate. The linear map provides a check on it. In a direct fit to historical outcomes, the score gain of a linear map over block refits ranged from .0005 to .0170. The linear estimate removes the part of the network's historical lead that the window does not confirm. We report a direction when the linear interval excludes zero and treat a direction supported only by the network as conditional on the absence of hindsight. Anything else is \emph{open}.

\section{Experiments}
\label{sec:tests}

\textbf{Domains.} The initial network procedure was developed on four domains (river flow, road traffic, electricity prices, electricity load; Table~\ref{tab:dev}) and tested on three that had played no part in it: the daily trading range of stocks in ten markets and groups, wind speed in 14 regions, and solar radiation in 14 regions, with records spanning 15 to 35 years.
\textbf{Models.} TTM-r3 \citep{ttm} with 90 and with 512 days of context and Toto-2.0 \citep{khwaja2026toto} with 4M parameters in the first registered test; Toto-2.0 with 22M, 313M and 1B, Chronos-2 \citep{chronos2} and TimesFM-2.5 \citep{timesfm} in the second. They are compared with 16 baselines, ridge regression and LightGBM with eight look-backs each, refitted along the record.
\textbf{Windows.} Six historical years per domain, each used as a proxy for a clean window, and the last 90 scored days of each. The reference record includes the window.
\textbf{Registration.} We registered the main network tests before running the corresponding models on these domains (Appendix~\ref{app:registered}).

\subsection{The Registered Tests}
\label{sec:registered}

\begin{table*}[t]
\caption{The registered tests: three domains held out during development of the network procedure, six windows each, eight pretrained models. Squared error of the estimated gaps with 95\% intervals, by either student and by anchored evaluation, a control variate made of the 16 baselines. Settled: gaps to 16 baselines at eight horizons whose 95\% interval excludes zero, and how many of these have the true sign; the window test gets an interval that allows for differences between years, as the students do.}
\label{tab:main}
\vskip 0.08in
\centering
\small
\setlength{\tabcolsep}{3.4pt}
\begin{tabular}{llcccccccc}
\toprule
 & & \multicolumn{3}{c}{Squared error left (window test $=1$)} & \multicolumn{2}{c}{95\% intervals hold, \%} & \multicolumn{3}{c}{Gaps settled, \% (right, \%)} \\
Domain & Window & anchors & network student & linear student & network & linear & window & network & linear \\
\midrule
\multicolumn{10}{l}{\emph{Three models with up to four million parameters}} \\
Trading range & 1 year & .68 & .026 (.016--.048) & .21 (.14--.26) & 99.9 & 99 & 3 (97) & 32 (100) & 12 (99.7) \\
 & 90 days & .64 & .021 (.014--.043) & .16 (.081--.26) & 99.9 & 99 & 4 (74) & 14 (99.6) & 3 (97) \\
Wind speed & 1 year & .75 & .060 (.045--.082) & .40 (.28--.58) & 99.8 & 99 & 4 (100) & 50 (100) & 20 (99.8) \\
 & 90 days & .89 & .034 (.020--.057) & .30 (.21--.42) & 100 & 99 & 1 (50) & 13 (100) & 4 (98) \\
Solar radiation & 1 year & .73 & .12 (.082--.19) & .47 (.37--.60) & 97 & 99 & 51 (100) & 84 (100) & 68 (100) \\
 & 90 days & 1.11 & .060 (.042--.085) & .31 (.21--.45) & 99.9 & 99.7 & 17 (99) & 48 (100) & 26 (99.9) \\
\midrule
\multicolumn{10}{l}{\emph{Five models with 22 million to one billion parameters}} \\
Trading range & 1 year & .71 & .039 (.025--.083) & .24 (.16--.31) & 99.8 & 99 & 1 (93) & 16 (100) & 6 (98) \\
 & 90 days & .63 & .030 (.019--.071) & .17 (.10--.24) & 99.9 & 99.5 & 3 (72) & 7 (99.6) & 1 (96) \\
Wind speed & 1 year & .69 & .075 (.052--.11) & .49 (.24--.88) & 99 & 98 & 7 (100) & 51 (99.9) & 34 (99.7) \\
 & 90 days & .86 & .033 (.016--.066) & .21 (.12--.35) & 100 & 99.6 & 1 (54) & 23 (100) & 10 (100) \\
Solar radiation & 1 year & .82 & .26 (.13--.49) & .63 (.49--.78) & 95 & 98 & 80 (100) & 98 (100) & 94 (100) \\
 & 90 days & 1.12 & .11 (.068--.19) & .46 (.24--.83) & 99 & 99 & 27 (100) & 69 (100) & 33 (100) \\
\bottomrule
\end{tabular}
\end{table*}

We tested three models with up to 4M parameters and five with 22M to 1B on the same windows. All 48 network conditions were met (Table~\ref{tab:main}). The network student cuts the squared error of a one-year window test by 74 to 97\% and that of a 90-day test by 89 to 98\%; our earlier method, anchored evaluation, cuts it by 37\% at most. With the registered block-variance intervals, the window test settles 1 to 80\% of the gaps, the student settles 7 to 98\%, and 99.6 to 100\% of these have the true sign. Ninety clean days with a student leave .074 to .80 of the squared error of a full clean year without one: for the judgment of a new model, waiting is worth less than imitating.

\textbf{A reference with documented training data.} The training corpus reported for the four sizes of Toto-2.0 excludes public series. For them the cut is 71 to 97\% over a year and 88 to 97\% over 90 days, and 95 to 100\% of the intervals hold. \textbf{Large models.} The relative imitation errors for the 1B and 4M Toto models are similar (Figure~\ref{fig:large}). The larger models leave more error on solar radiation, particularly over a year (.21 to .30 of the error left against .15), and there one condition was met with little to spare.

\textbf{Interval width and coverage.} Nominally 95\%, those of the network student hold in 94.9 to 100\% of the cases, mostly 99 to 100. They are still 2.8 to 3.8 times narrower than those of the window estimate using the registered block variance. In hindsight, in the first test .39 to .85 of the width would have done. On the four development domains the corresponding factor ranges from .56 to 1.18, and the factors pooled there, .89 for a year and .91 for 90 days, would have held in 96 to 100\% (Table~\ref{tab:widths}). We report the intervals as registered.

\textbf{The linear student} uses the same queries with fewer degrees of freedom. It cuts the squared error by 37 to 79\% over a year and by 54 to 84\% over 90 days, and from one-year windows it settles 5.6 to 94.4\% of the gaps, the window estimate 1.2 to 80\%. All 42 conditions set for it were met.

\textbf{The mean of many places.} Holding out whole places met all 20 criteria on two further models and separate window years. Relative squared error was .008 to .14 and coverage was 99 to 100\% (Table~\ref{tab:places}). For the five large models, this rule met 18 of 20 criteria and raised annual solar coverage from 44.2\% to 96.7\%. Both missed criteria concern that same setting (Appendix~\ref{app:registered}).

\textbf{Which of two pretrained models?} That is the question of a leaderboard, when both training histories are uncertain. With a student of each both can, and .16 to .30 of the squared error of a one-year window test is left. The better model is named in 91 to 98\% of the cases, by the window test in 81 to 99\%. Of 18 registered conditions 17 were met (Appendix~\ref{app:registered}).

\subsection{What Else One Could Do}
\label{sec:rivals}

\begin{table}[t]
\caption{Other ways to use the same clean window. Squared error left (window test $=1$), three pretrained models of the first registered test and the small networks of Table~\ref{tab:leak}. $+$: \textbf{added after the tests}.}
\label{tab:rivals}
\vskip 0.08in
\centering
\footnotesize
\setlength{\tabcolsep}{2.6pt}
\begin{tabular}{lcccccc}
\toprule
 & \multicolumn{2}{c}{Range} & \multicolumn{2}{c}{Wind} & \multicolumn{2}{c}{Solar} \\
 & 1 yr & 90 d & 1 yr & 90 d & 1 yr & 90 d \\
\midrule
\multicolumn{7}{l}{\emph{Pretrained models, 16 baselines}} \\
Anchored evaluation & .68 & .64 & .75 & .89 & .73 & 1.1 \\
Taught the outcomes$^{+}$ & 1.9 & 2.8 & 1.7 & 3.2 & 2.8 & 5.2 \\
\quad best coefficient$^{+}$ & .88 & .96 & .76 & .76 & .87 & 1.0 \\
Network student & .026 & .021 & .060 & .034 & .12 & .060 \\
Linear student & .21 & .16 & .40 & .30 & .47 & .31 \\
\midrule
\multicolumn{7}{l}{\emph{Pretrained models, eight ridge baselines}} \\
Model's own backtest & \multicolumn{6}{c}{0 by definition: assumed sound} \\
Model scored backwards$^{+}$ & .15 & .038 & .33 & .067 & .96 & .089 \\
Network student & .033 & .024 & .076 & .038 & .16 & .059 \\
Linear student & .27 & .18 & .50 & .33 & .63 & .30 \\
\midrule
\multicolumn{7}{l}{\emph{Networks that have seen the years, eight ridge baselines}} \\
Model's own backtest & 4.4 & -- & 21 & -- & 5.6 & -- \\
Model scored backwards$^{+}$ & .33 & -- & .51 & -- & 1.4 & -- \\
Network student & 2.3 & -- & 9.4 & -- & 2.5 & -- \\
Linear student & .071 & -- & 1.2 & -- & .75 & -- \\
\bottomrule
\end{tabular}
\end{table}

Table~\ref{tab:rivals} puts four rivals beside the students, on the three domains and the models of the first registered test. Anchored evaluation was part of that test; the others were \emph{added after it}.

\textbf{Teach outcomes, not answers.} A learned control variate takes a student with the same inputs, window and correction, but the \emph{outcomes} as targets. It is a forecaster fitted to one short window. We show the version that did best on the whole, a linear map judged on whole blocks of days that it has not seen (Appendix~\ref{app:registered}). As it is, it makes the squared error 1.7 to 5.2 times as large. Control variates protect themselves by a coefficient; with the one that is \emph{best in hindsight} for each column of the table, .76 to 1.0 of the error is left. One year is as short for learning outcomes as it is for scoring; answers have no noise. Taught the outcomes of earlier years too, it would be one more baseline, and these are what anchoring uses.

\textbf{Score the model backwards.} If $f$ may be asked about the past read backwards, it could be \emph{scored} there as well, against baselines refitted on the turned record. This is the closest rival, and it needs no student. It leaves .15 to .96 of the squared error over a year and .038 to .089 over 90 days, more than the network in every column and less than the linear student in all but one; on the networks that have seen the years .33 to 1.4, where their own backtest leaves 4.4 to 21. Scoring backwards changes the target and provides no interval for the forward gap. On solar radiation its error is close to that of a one-year test. We therefore ask backwards but score forwards.

\textbf{The model's own backtest} leaves no error at all \emph{if the model is sound}, since that is how the truth is defined here. Under contamination the picture changes. Where hindsight was planted (Section~\ref{sec:leak}), it gets 1.0 to 90\% of the comparisons wrong. Nothing in the backtest tells the two cases apart. The students offer a separate check (Section~\ref{sec:use}).

\subsection{Why It Works}
\label{sec:why}

\textbf{Distance has a price.} Across forecaster pairs, mean squared forecast distance and the variance of the yearly score gap have a correlation of .94 on logarithmic scales (Figure~\ref{fig:price}). A baseline, chosen for being a decent forecaster, ends up 2.8 (rivers) and 4.3 (prices) times as far from $f$ as the student. This association supports the role of imitation accuracy in Theorem~\ref{thm:main}.

\textbf{Which questions, and how many clean days.} Forward questions alone leave .018 to .055 of the squared error, backward ones alone .025 to .11, both together .007 to .037 (Table~\ref{tab:vary}). One month is enough to begin with: thirty clean days with a student leave .085, .19, .43, .017 of the squared error of a whole clean year without one (prices, load, rivers, traffic; Figure~\ref{fig:days}).

\subsection{Planted Hindsight}
\label{sec:leak}

We planted hindsight in small networks by training on historical outcomes at sampled origins outside the window and its buffer. We saved them after 2, 6, 20 and 60 passes. We also used Toto-2.0 and Chronos-Bolt \citep{chronos}, tuned on historical outcomes for 1, 3 and 9 passes. Five refits estimate the reference gap, each omitting origins in the block it scores (Appendix~\ref{app:registered}).

\begin{table}[t]
\caption{Models that have seen the test years, judged from one held-out year; registered tests. Hold: \% of the 95\% intervals that contain the block-refit gap. Wrong: \% with the wrong sign, for the backtest of all gaps, for the students of those that they settle. Left: squared error of the linear student, window test $=1$. $\ast$: condition missed. All 16 test sets: Table~\ref{tab:leakall}.}
\label{tab:leak}
\vskip 0.08in
\centering
\footnotesize
\setlength{\tabcolsep}{2.8pt}
\begin{tabular}{lcccccc}
\toprule
 & Backtest & \multicolumn{2}{c}{Network} & \multicolumn{3}{c}{Linear student} \\
Domain & wrong & hold & wrong & hold & wrong & left \\
\midrule
\multicolumn{7}{l}{\emph{Small networks trained on the test years, four stages each}} \\
Electricity load & 90 & 1.0 & 85 & 98.4 & 1.9 & .86 \\
Road traffic & 1.0 & 64 & 0.7 & 42\rlap{$^{\ast}$} & 48\rlap{$^{\ast}$} & .32 \\
Trading range & 52 & 57 & 19 & 100 & 0 & .058 \\
Wind speed & 55 & 26 & 28 & 98.7 & 0 & .95 \\
Solar radiation & 13 & 21 & 5.6 & 99.8 & 0 & .44 \\
Road traffic, again & 6.3 & 29 & 0.4 & 100 & 0 & .23 \\
\midrule
\multicolumn{7}{l}{\emph{Toto-2.0 and Chronos-Bolt tuned on the test years}} \\
Electricity load & 56 & 41 & 42 & 99.7 & 0.1 & .53 \\
Road traffic & 1.1 & 81 & 0.3 & 100 & 0 & .10 \\
Trading range & 33 & 60 & 12 & 94.6 & 2.1 & .12 \\
Wind speed & 45 & 89 & 1.6 & 100 & 0 & .74 \\
Solar radiation & 7.0 & 94.3 & 0.6 & 100 & 0 & .49 \\
\bottomrule
\end{tabular}
\end{table}

\begin{figure*}[t]
\centering
\includegraphics[width=\textwidth]{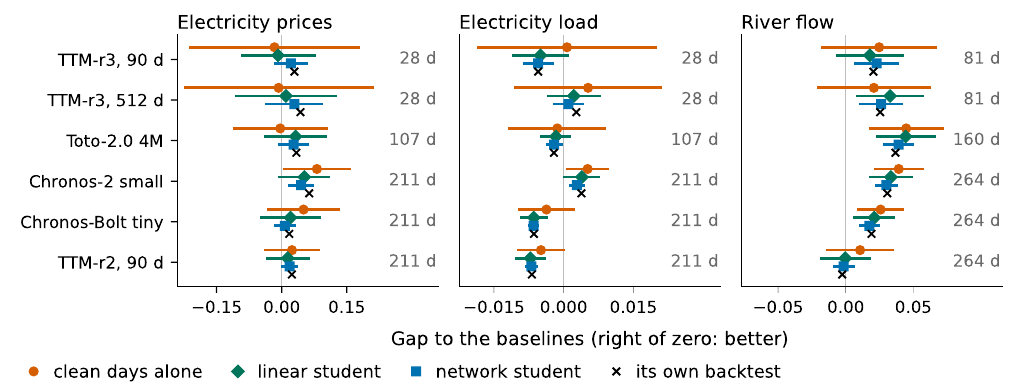}
\caption{Six released models on the clean days of 2026: mean gap to the 16 baselines. Bars average the endpoints of nominal 95\% intervals over horizons and baselines. d: number of clean days. Crosses: the model's own backtest over the whole record, which the method does not see.}
\label{fig:use}
\end{figure*}

The network student learns some of the past through the function: on the small networks its short intervals hold in only 1.0 to 64\% of the cases (Table~\ref{tab:leak}). In four of the five domains 98.4 to 100\% of the linear student's intervals hold, and 0 to 1.9\% of its verdicts are wrong. Road traffic missed both conditions (42\% hold, 48\% are wrong), so 8 of 10 were met. The record sampled one weekday per place while the window included all seven. The registered all-weekday test met both criteria. Excluding this repeat, 94.6 to 100\% of its intervals hold in 14 of 15 sets, those known before and the released models below included (Table~\ref{tab:leakall}). Across the small networks meeting both criteria, the linear student settles 6.6 to 60\% of the gaps, the window estimate 0.2 to 52\%.

\begin{figure}[t]
\centering
\includegraphics[width=\columnwidth]{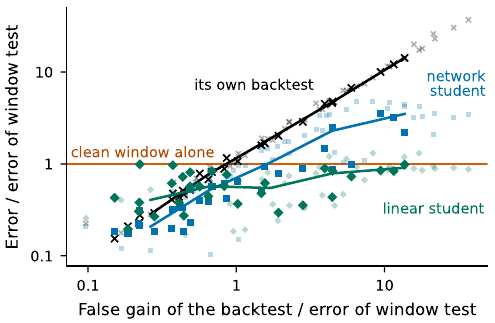}
\caption{All 74 training checkpoints with planted hindsight. Horizontal: how much the backtest of a model flatters it. Vertical: root mean square error of three evaluations. Both in units of the error of the clean window alone. Full marks: 30 checkpoints of tuned released models. Faint marks show 44 checkpoints of small networks. Lines join medians.}
\label{fig:dose}
\end{figure}

\textbf{Released models} behave alike. After nine passes a backtest flatters Chronos-Bolt by 3 to 14 times the error of the window test and gives 67\% of its gaps the wrong sign; there the intervals of the linear student hold in 98.6\% of the cases, those of the network in 50\%. All 13 conditions of this registered test were met. Figure~\ref{fig:dose} puts all of them together. Among checkpoints whose backtest gain exceeds the window RMSE, the largest RMSE relative to the window is 4.8 for the network and 1.3 for the linear student.

\begin{figure}[t]
\centering
\includegraphics[width=\columnwidth]{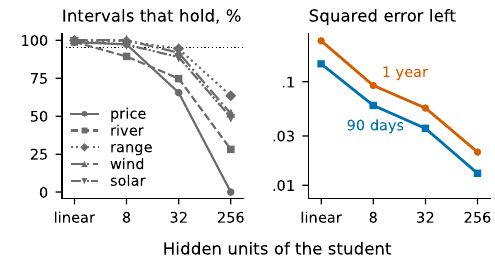}
\caption{Student size trades off imitation accuracy and resistance to hindsight. Left: share of the 95\% intervals that hold for networks that have seen the years (one line per domain, four stages of a network each). Right: squared error left in the historical evaluation (window test $=1$).}
\label{fig:capacity}
\end{figure}

\textbf{How large may a student be?} Figure~\ref{fig:capacity} fills the space between the two: a linear map, and that map plus two hidden layers of 8, 32 and 256 units, all read as the linear student is. Of the false gain of the backtests a median of 5.2, 6.8, 12 and 39\% is still in the estimate, and the intervals hold in at least 96.2, 69, 21 and 0\% of the cases for every single network. In return the squared error left on pretrained models falls (.25, .092, .056 and .021 for a year). This pattern motivates the two student capacities in Algorithm~\ref{alg:main}.

\subsection{In Use: Which Backtests Can Be Trusted}
\label{sec:use}

We evaluate six released models on prices, load and rivers using the 28 to 264 available days of 2026 after the weights were uploaded (Figure~\ref{fig:use}). This application uses series folds. We summarize each model and domain by averaging interval endpoints over horizons and baselines. The resulting ranges exclude zero in 5 of 18 cases for the window estimate, 7 for the linear student and 12 for the network. The median window width is 1.3 times the linear width and 2.8 times the network width. Whenever both students report a direction, they agree.

\textbf{What are the backtests of these models worth?} A backtest above the linear student's upper endpoint flags a possible advantage from hindsight. This occurred in 29 of 40 cases with planted hindsight. For the six released models, all 18 backtests lie within both students' ranges. The median distance from the backtest to the lower endpoint is .014 for the linear student and .008 for the network, against a median absolute gap of .020. This agreement gives a measure of how closely the historical scores match a check based on post-release forecasts.

\section{Limitations}
\label{sec:limits}

\textbf{What a student can and cannot replace.} The estimate is about the behavior of $f$ on series like those of the record. Imitation can transfer information about the record when it affects the answers used for training. The linear student was more resistant to this effect in the planted tests, at the cost of wider intervals.

\textbf{Imitation has to carry over.} The student must imitate on past contexts read forwards, and it has seen these only backwards. A model whose answers depend on the direction of time in a way that neither the window nor the flipped contexts show would be imitated badly there, unnoticed.

\textbf{One window is one draw.} If the model happens to do badly against its own student in that year, the estimate moves with it, for all places at once: the interval allows for such years, but places fail together. It does not allow for a window of another kind than the record, like all weekdays against one (Section~\ref{sec:leak}). For the mean of many places, whole-place holding out meets the coverage criterion in both registered tests (Table~\ref{tab:places}).

\textbf{Scope.} We studied forecasters of single series from their own past, eight horizons and absolute error. A model with covariates needs a student with the same inputs; a probabilistic one needs answers for quantiles. Nothing in the algorithm is tied to time series; it needs a short test period, and contexts with outcomes from others. A case that we have not tried: language models that forecast events.

\section{Conclusion}
\label{sec:conclusion}

A short window offers many more examples of how a forecaster behaves than of how it performs across years. Distilling these answers lets us backtest a student over decades and use the window to correct the residual gap. The network improves precision in the historical tests, while the linear student provides a check when the teacher may have seen the outcomes. Whoever releases a forecaster can publish such a backtest with it.

\section*{Impact Statement}

This paper is about how pretrained forecasters are evaluated. Its aim is to measure long-run performance while limiting the influence of memorized outcomes. A wrong verdict can still occur, and forecasts are used where errors cost money or energy, so a settled gap should not be read as a promise for a single year. Imitating a model needs many of its answers, which a provider may restrict; the students are made for evaluation and are too coarse to serve in the model's place.

\section*{AI Disclosure Statement}

The authors identified the research problem, proposed the central idea, designed the algorithm and refined it in light of the experimental results. Codex (OpenAI) and Claude (Anthropic) assisted with literature searches, implementing the code, running the experiments and revising the manuscript, including checks of derivations, tables and figures. The authors checked the manuscript, code and results and take responsibility for the work.

\newpage
\appendix
\onecolumn

\section{Proofs and Remarks}
\label{app:proofs}

Write the outcome of a series on day $t$ as $y_t$, with $x_t$ the context, known at the origin day. The students are $S=\mathcal{A}\bigl((x,f(x))_{x\in Q},\omega\bigr)$, functions of the contexts $Q$ that are asked about, of the answers and of the seed $\omega$ of their training.

\textbf{Proof of Proposition~\ref{prop:hindsight}.} If $f=f^{\circ}$ on $Q$, all students of $f$ and of $f^{\circ}$ are the same. The estimate uses, besides the students and the outcomes, the scores $s_t(f)$ and the distances $\overline{(f-S_-)^2}$ of the window, whose contexts are in $Q$; so it is the same, and so is $v_S$. $\square$

Here the query set, training seeds and the rest of the data are held fixed. Reversing the context avoids requesting the historical forward continuation. The next result also allows memory to affect the answers to the queries.

\textbf{Proof of Theorem~\ref{thm:main}.} The absolute error is one-Lipschitz, $\bigl||y-u|-|y-v|\bigr|\le|u-v|$ for all $y$. Averaged over the series and days of the window this gives, for any outcomes,
\begin{equation}
\bigl|\,\overline{s(f)-s(S)}_W\bigr|\le\|f-S\|_W .
\label{eq:lipschitz}
\end{equation}
Condition on the record, $f$ and the fixed student $S$. By the assumption on the window, $\mathbb{E}_W\,\overline{s(f)-s(S)}_W=s(f)-s(S)$. With the definition \eqref{eq:optimism},
\begin{equation*}
\hat\theta-\theta=\underbrace{\overline{s(S)-s(b)}_R-\bigl(s(S)-s(b)\bigr)}_{o(S)}+\underbrace{\overline{s(f)-s(S)}_W-\bigl(s(f)-s(S)\bigr)}_{\xi},\qquad \mathbb{E}_W\,\xi=0 .
\end{equation*}
Since $o(S)$ is fixed, $\mathbb{E}_W(\hat\theta-\theta)^2=o(S)^2+\mathbb{E}_W\xi^2$. The first term is at most $\sup_{g\in\mathcal{C}}o(g)^2$, whatever $f$ is, because $S\in\mathcal{C}$. The second is a variance, so it is at most $\mathbb{E}_W\bigl(\overline{s(f)-s(S)}_W\bigr)^2\le\mathbb{E}_W\|f-S\|_W^2$ by \eqref{eq:lipschitz}. This is \eqref{eq:main}.

\emph{The rate.} Let the record have $n$ i.i.d.\ days, one series a day, inputs $x\in\mathbb{R}^p$ with $\mathbb{E}\|x\|^2\le p$ (standardized inputs), and let $\mathcal{C}$ be the maps $x\mapsto\beta^{\top}x$ with $\|\beta\|\le\Lambda$. Write $\ell_g=|y-g(x)|$, $\ell_0=|y|$, and $P_n$, $P$ for the mean over the record and in the long run. Then $-o(g)=(P_n-P)(\ell_g-\ell_0)+(P_n-P)(\ell_0-\ell_b)$. The functions $u\mapsto|y-u|-|y|$ are one-Lipschitz and vanish at zero, so symmetrization and contraction, each with a factor of two for a supremum of absolute values \citep{bartlett2002}, give
\begin{equation*}
\mathbb{E}\sup_{g\in\mathcal{C}}\bigl|(P_n-P)(\ell_g-\ell_0)\bigr|\le 4\,\mathbb{E}\sup_{\|\beta\|\le\Lambda}\Bigl|\tfrac1n\sum_{t}\epsilon_t\,\beta^{\top}x_t\Bigr|\le\frac{4\Lambda}{n}\Bigl(\mathbb{E}\sum_t\|x_t\|^2\Bigr)^{1/2}\le 4\Lambda\sqrt{p/n},
\end{equation*}
and the second term has mean absolute value at most $\bigl(\mathbb{E}\,b(x)^2/n\bigr)^{1/2}=\|b\|/\sqrt n$, where $\|b\|$ is the root mean square of the forecasts of $b$. For a fixed set of series with equal weights, average these bounds across series, assuming the same moment bounds for each. For $S$ independent of the record, conditioning on $S$ gives $\mathbb E\,o(S)=0$ by identical sampling. $\square$

\textbf{The fitted student.} For the full student $S$ and its held-out predictions $S_-$, the exact error in \eqref{eq:twin} is
\[
o(S)+\left[\overline{s(f)-s(S)}_W-(s(f)-s(S))\right]
+\overline{s(S)-s(S_-)}_W .
\]
The last term measures the change from using held-out predictions. The bracket need not be centered conditional on a student trained on the same window. The fixed-student bound motivates the design. The registered tests evaluate the full procedure, including the short-window adjustment for $L$.

\textbf{How large is the second term here?} The supremum is a worst case over all linear maps, also those that forecast badly. To measure the gain in an actual fit we minimized weighted absolute error approximately, using twelve iteratively reweighted least-squares steps. We compared a fit on the record outside the window to fits omitting the block scored (five blocks with a fourteen-calendar-day buffer on forecast origins). The gain was .0011 on trading range, .0008 on wind speed, .0005 on solar radiation, .0170 on electricity prices, .0009 on river flow (mean of places and horizons; the largest for a single place and horizon is .0333). The networks of Section~\ref{sec:leak} gain .002 to .83 in their own backtests.

\textbf{Without hindsight, a bound that needs no window.} If $f$ is sound, the backtest of $S$ alone misses that of $f$ by at most $\|f-S\|_R$, by \eqref{eq:lipschitz} on the record. Equality holds, for example, if $y\ge f(x)\ge S(x)$ throughout. The observed errors are much smaller, so the algorithm calibrates the distance empirically.

\textbf{Outcomes in the inputs.} The contexts themselves hold outcomes: a reversed context that ends after day $t$ shows the student what happened on day $t$, as an input. Could the student make use of it when it later forecasts day $t$? With forward contexts it can, since the context of day $t+10$ is that of day $t$ moved by ten places, and this spoils the hold-out of days. Reversal breaks this particular alignment. We tested it on TTM-r2, which may be asked about any day of the development domains: one student was taught questions from the years on which it is judged, another as many from the other years. If the first knows more of what followed on day $t$, the difference of their forecasts points to the part of the outcome that $f$ did not foresee. The slopes (standard errors) are $-$.02 (.026) on rivers and .04 (.038) on prices for backward questions, .05 (.041) and .00 (.037) for forward ones with the fortnight of day $t$ left out. Nothing is detected in either.

\textbf{One student or four.} Algorithm~\ref{alg:main} runs the student of the whole window through the record in place of the composite that uses the corresponding held-out student for each series. The two estimates differ by the gap between students, which is known on the whole record; on our data they are equally good (root mean square error against that of the window test .083 to .25 for the first and .083 to .25 for the second, over the domains and lengths of Table~\ref{tab:dev}).

\begin{figure}[!ht]
\centering
\begin{minipage}[t]{.48\textwidth}
\centering
\includegraphics[width=3.2in]{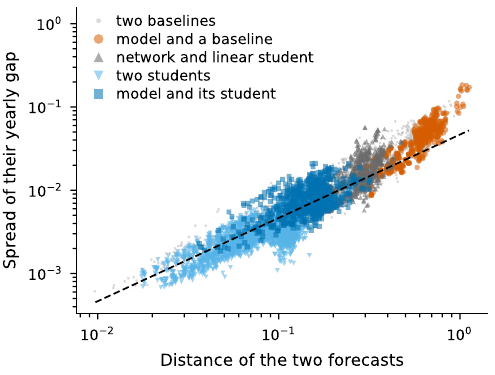}
\caption{Root mean square distance of the forecasts of two forecasters against the standard deviation of their yearly gap; one point for each pair, place and horizon, prices and rivers, TTM-r2. Dashed: proportional.}
\label{fig:price}
\end{minipage}\hfill
\begin{minipage}[t]{.48\textwidth}
\centering
\includegraphics[width=3.2in]{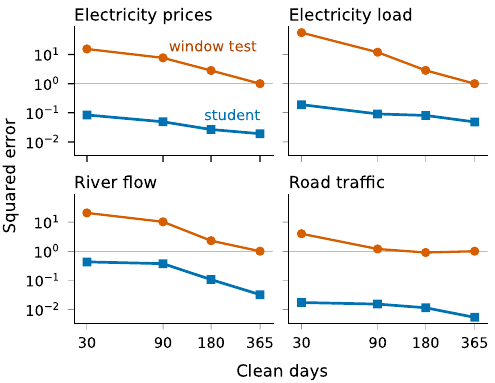}
\caption{Squared error by the length of the clean window, for the window test and for the network student (TTM-r2; window test of one year $=1$; six windows of the development domains).}
\label{fig:days}
\end{minipage}
\end{figure}

\textbf{Why distance is the currency.} The bound uses the square of a mean absolute distance. For calibration we use a related quantity, the mean squared forecast distance, and model the variance as proportional to it. Figure~\ref{fig:price} checks this on pairs of forecasters that are free to run through the record. The standard deviation of the yearly gap per unit of distance (root mean squares over places and horizons) is, for prices and rivers, .062 and .051 for the model and its student; .038 and .043 for pairs of large students; .072 and .053 for the network and the linear student; .086 and .061 for the model and a baseline; .080 and .070 for two baselines. So the price is not the same for all pairs. The algorithm pools all pairs of students, which gives .062 and .051, what the model and its student pay; that they agree could be found out only because this model may be asked about all years.

\section{Domains, Models and Settings}
\label{app:settings}

\textbf{Domains on which the algorithm was built.} River flow (daily discharge at gauges in 14 regions of the United States), road traffic (daily flow at sensors in nine districts of California), electricity prices (23 countries of Europe) and electricity load (26 countries). We used these domains to develop the network procedure. Table~\ref{tab:dev} has the results.

\begin{table}[!ht]
\caption{The domains on which the algorithm was built: three to eighteen windows each. Columns as in Table~\ref{tab:main}.}
\label{tab:dev}
\vskip 0.08in
\centering
\small
\setlength{\tabcolsep}{3.4pt}
\begin{tabular}{llcccccccc}
\toprule
 & & \multicolumn{3}{c}{Squared error left (window test $=1$)} & \multicolumn{2}{c}{95\% intervals hold, \%} & \multicolumn{3}{c}{Gaps settled, \% (right, \%)} \\
Domain & Window & anchors & network student & linear student & network & linear & window & network & linear \\
\midrule
Electricity prices & 1 year & .53 & .061 (.027--.093) & .28 (.19--.43) & 97 & 99 & 5 (98) & 53 (99.6) & 24 (99.7) \\
 & 90 days & .45 & .010 (.005--.013) & .087 (.060--.12) & 97 & 99 & 21 (89) & 33 (99.8) & 8 (96) \\
Electricity load & 1 year & .49 & .033 (.021--.049) & .21 (.13--.34) & 98 & 99.7 & 52 (100) & 97 (100) & 85 (100) \\
 & 90 days & .94 & .007 (.005--.009) & .089 (.060--.13) & 100 & 100 & 19 (100) & 94 (100) & 45 (100) \\
River flow & 1 year & .82 & .047 (.020--.12) & .32 (.23--.55) & 95 & 98 & 32 (100) & 70 (100) & 50 (99.8) \\
 & 90 days & .67 & .036 (.019--.077) & .24 (.16--.38) & 91 & 97 & 16 (87) & 28 (98) & 11 (98) \\
Road traffic & 1 year & .72 & .019 (.005--.21) & .12 (.030--.31) & 93 & 94 & 66 (100) & 97 (100) & 92 (99.8) \\
 & 90 days & .69 & .020 (.010--.031) & .11 (.056--.34) & 100 & 100 & 32 (100) & 94 (100) & 87 (100) \\
\bottomrule
\end{tabular}
\end{table}

\textbf{Domains of the registered tests.} \emph{Trading range}: $\log\log(\mathrm{high}/\mathrm{low})$ of a stock's day, the usual proxy of its volatility \citep{alizadeh2002}, for ten groups of up to 150 stocks (four in the United States, three in Hong Kong, three in India) with a price range on at least 95\% of the days of their market; scored 2005--2023, India from 2009. The names are those of today, so firms that were delisted are missing; all models are compared on this selected panel. \emph{Wind}: logarithm of the daily mean wind speed at 10~m in 14 windy regions, 150 grid cells each (MERRA-2 through NASA POWER), scored 1991--2025. \emph{Solar}: logarithm of the daily solar radiation at the ground in 14 regions, 150 grid cells each (CERES SYN1deg through NASA POWER), scored 2006--2025. In each place a dozen (wind, solar) or two dozen series (range) are scored; the others serve as further series to ask about. Horizons are 1--7 and 14 days, forecasts are relative to the mean of the last 28 days, and the score of a day is minus the mean absolute error over the series of the place.

\textbf{Baselines.} Ridge regression and LightGBM, eight look-backs each, refitted every two years on five years of data for trading range and solar, and every three years on ten years for wind and rivers. Prices, load and traffic use annual refits on two years of data. These 16 are the baselines of all tables, and the anchors of anchored evaluation.

\textbf{Pretrained models.} Development: TTM-r2 with 90 days of context \citep{ttm} and, for the study of long contexts, Chronos-Bolt tiny \citep{chronos}. First registered test: TTM-r3 for daily data with 90 and with 512 days of context, and Toto-2.0 with four million parameters and 512 days. Second: Toto-2.0 with 22 million, 313 million and one billion parameters, Chronos-2 (120 million) and TimesFM-2.5 (200 million), with 512 days. The forecast is the median, of TimesFM-2.5 and TTM the point forecast. All are used zero-shot on the raw context, one series at a time.

\textbf{Questions.} Forwards: every day of the window for the scored series and, for up to 40 further series of a place, a random part of the days, so that they add up to 1.5 times the scored rows; 35 to 190 thousand questions for a year. Backwards: 150{,}000 contexts, spread evenly over the places, with the day drawn from the whole record and the series from the scored ones or from all; half are turned upside down around their mean. On one processor core the questions of a one-year window take 1 to 7 minutes for the two small models of the development, the backward questions, which are asked once for all windows, 3 to 7 minutes, and the training of all students with their run through the record 3 to 8 minutes.

\textbf{Students.} The context, minus its mean and over its standard deviation, enters as the last 64 days and as means over pieces that grow by 15\% each, back to its first day. The linear student and the initial linear part of the network use weighted ridge regression on standardized features, with a penalty of $10^{-3}$ on the mean squared loss scale, including the intercept. The network adds two hidden layers of 256 units (GELU). Loss: squared error of the answers on the scale of the context, weighted by the context-to-place scale ratio relative to its median, clipped to $[0.1,10]$. AdamW, learning rate $.002$ with a one-cycle schedule, batches of 512, at most 6{,}000 steps. Four partial students leave out a quarter of the series of the window each, over all its days, and are taught all backward answers; the fifth coarse student is the linear map alone. The main tests subsample every $n$th eligible day, choosing $n$ for a target budget of 450{,}000 rows. The reference is computed on the same days by asking $f$, in a separate program whose output the student does not see.

\textbf{What is asked, what is held out, how much student} (Table~\ref{tab:vary}). With forward answers alone something has to be held out of the window, and neither way is good everywhere. Holding out fortnights, the usual advice for time series, leaves .035 to .055. Holding out series leaves .018 to .047, but on prices only 71 to 77\% of the intervals hold, since the zones of a power market copy each other. Backward answers alone need no holding out and leave .025 to .11. Both kinds together leave .007 to .037. A tenth of the backward questions would have done as well (.008 to .031). With a fourth of the hidden units .018 to .076 is left, with twice as many .004 to .032.

\begin{table}[h]
\caption{What the student is taught, and one setting changed at a time: TTM-r2 on prices (one window) and rivers (two windows). Squared error left (window test $=1$) and the lowest share of 95\% intervals that hold in the four columns. The lower part was made when the settings had been fixed and the registered test had been started.}
\label{tab:vary}
\vskip 0.08in
\centering
\small
\setlength{\tabcolsep}{3pt}
\begin{tabular}{lccccc}
\toprule
 & \multicolumn{2}{c}{Prices} & \multicolumn{2}{c}{Rivers} & Hold, \\
Lesson or setting & 1 yr & 90 d & 1 yr & 90 d & \% \\
\midrule
outcomes, series held out, best coefficient & .94 & .69 & 1.00 & .98 & -- \\
forwards only, fortnights held out & .055 & .035 & .049 & .044 & 94 \\
forwards only, series held out & .047 & .025 & .027 & .018 & 71 \\
backwards only & .030 & .025 & .11 & .085 & 90 \\
\midrule
15,000 backward questions & .025 & .008 & .030 & .031 & 91 \\
50,000 backward questions & .017 & .007 & .033 & .030 & 91 \\
no further series in the window & .014 & .010 & .046 & .043 & 92 \\
network with 64 units & .032 & .018 & .060 & .076 & 83 \\
network with 512 units & .012 & .004 & .032 & .030 & 91 \\
\midrule
as in the paper (both; 150,000; 256 units) & .013 & .007 & .032 & .037 & 91 \\
\bottomrule
\end{tabular}
\end{table}

\textbf{Is the correction needed?} Without it the network's own gap leaves .026 to .11 of the squared error of the window test over a year on the development domains and .005 to .019 over 90 days. For the short window that is as good as with the correction, whose noise then costs more than the bias it removes. We keep it at all lengths to anchor the estimate to the observed behavior of $f$.

\section{The Registered Tests in Detail}
\label{app:registered}

Table~\ref{tab:all} lists all 17 registered tests. Each was judged once against criteria recorded before its results were examined. The network procedure was fixed in test 9. The pair and linear analyses were registered while runs were in progress, before their results were read. Tests 15 and 17 specify the whole-place rule.

\textbf{What was fixed (test 9).} The code of the algorithm and of the test, the 38 panels and 804 files of baseline scores (by digest), the three pretrained models, the window years and the conditions. Before registration we checked the program on two window years per domain using the seven-day mean as a stand-in for $f$. Window years were spread evenly over the record without looking at any score: 2006, 2009, \dots, 2021 for trading range, 1994, 2000, \dots, 2024 for wind and 2007, 2010, \dots, 2022 for solar, each once as a whole year and once with its last 90 scored days.

\textbf{Conditions,} for each domain and each length. (1) \emph{Error}: the squared error of the estimate over that of the window test; the whole 95\% interval below $.5$. (2) \emph{Interval}: at least 90\% of the 95\% intervals hold the true gap. (3) \emph{Verdicts}: at least 95\% of the gaps called different from zero have the true sign, and more gaps are called than by the window estimate with its registered interval. (4) \emph{Predecessor}: squared error over that of anchored evaluation; the whole 95\% interval below one. The intervals of (1) and (4) use 2{,}000 bootstrap draws of window years, resampling places within each drawn year and keeping the models together. For (3) the window point estimate uses only $W$. Its registered variance estimate adds $v_N$ to the block variance of the network-to-baseline gap. The usual interval instead uses a Bartlett estimate from daily window differences. A case is one place, one window and one model and holds the gaps to 16 baselines at eight horizons. All 24 were met. The window test over a year misses the true gap by 29\% to 157\% of its size, the network student by 10\% to 25\% (root mean squares). Its usual interval, from the days of the window, holds in 84 to 98\% of the cases over both tests with pretrained models.

\begin{table}[!ht]
\caption{The two registered tests, model by model. Columns as in Table~\ref{tab:main}; missed: relative mean squared imitation error, averaged over places and windows (computed for the models of the second test and Toto-2.0-4M).}
\label{tab:models}
\vskip 0.08in
\centering
\scriptsize
\setlength{\tabcolsep}{3pt}
\begin{tabular}{lllccccccccccc}
\toprule
 & & & \multicolumn{3}{c}{Squared error left (window test $=1$)} & \multicolumn{2}{c}{Hold, \%} & \multicolumn{3}{c}{Settled, \%} & \multicolumn{2}{c}{Right, \%} & Missed, \\
Domain & Window & Model & anchors & network student & linear student & netw. & linear & window & netw. & linear & netw. & linear & \% \\
\midrule
Range & 1 year & TTM-r3, 90 days & .67 & .022 (.012--.043) & .22 (.17--.33) & 100 & 99.8 & 4 & 43 & 17 & 100 & 100 & -- \\
 &  & TTM-r3, 512 days & .67 & .023 (.012--.046) & .12 (.060--.19) & 99.6 & 99 & 2 & 37 & 14 & 100 & 100 & -- \\
 &  & Toto-2.0-4M & .70 & .032 (.018--.082) & .29 (.18--.37) & 100 & 98 & 2 & 15 & 5 & 100 & 98 & 13 \\
 &  & Toto-2.0-22M & .71 & .037 (.021--.086) & .28 (.17--.41) & 100 & 98 & 1 & 16 & 5 & 100 & 96 & 14 \\
 &  & Toto-2.0-313M & .71 & .041 (.021--.12) & .27 (.18--.42) & 99 & 99 & 1 & 16 & 5 & 100 & 98 & 15 \\
 &  & Toto-2.0-1B & .71 & .044 (.024--.11) & .27 (.17--.42) & 99.6 & 98 & 1 & 15 & 6 & 99.9 & 97 & 16 \\
 &  & Chronos-2 & .73 & .051 (.033--.085) & .21 (.11--.29) & 100 & 99.6 & 1 & 9 & 3 & 100 & 100 & 19 \\
 &  & TimesFM-2.5 & .71 & .025 (.016--.044) & .16 (.082--.23) & 100 & 100 & 2 & 25 & 9 & 100 & 100 & 15 \\
\addlinespace[2pt]
 & 90 days & TTM-r3, 90 days & .63 & .022 (.012--.045) & .20 (.11--.31) & 99.8 & 99 & 4 & 22 & 7 & 99.8 & 99 & -- \\
 &  & TTM-r3, 512 days & .68 & .013 (.008--.034) & .094 (.047--.19) & 100 & 99.6 & 4 & 14 & 2 & 100 & 95 & -- \\
 &  & Toto-2.0-4M & .59 & .033 (.019--.069) & .22 (.11--.33) & 99.8 & 99 & 2 & 6 & 1 & 98 & 86 & 14 \\
 &  & Toto-2.0-22M & .60 & .033 (.021--.070) & .19 (.11--.28) & 100 & 99 & 3 & 6 & 1 & 100 & 87 & 14 \\
 &  & Toto-2.0-313M & .60 & .030 (.016--.076) & .18 (.10--.25) & 99.8 & 99 & 2 & 9 & 1 & 100 & 95 & 15 \\
 &  & Toto-2.0-1B & .60 & .037 (.021--.085) & .18 (.10--.26) & 99.8 & 99 & 2 & 8 & 0 & 99 & 100 & 16 \\
 &  & Chronos-2 & .68 & .032 (.019--.086) & .15 (.071--.25) & 99.8 & 99.8 & 4 & 3 & 1 & 98 & 91 & 21 \\
 &  & TimesFM-2.5 & .66 & .022 (.013--.053) & .15 (.074--.20) & 100 & 99.8 & 3 & 11 & 2 & 100 & 100 & 16 \\
\midrule
Wind & 1 year & TTM-r3, 90 days & .84 & .031 (.024--.042) & .32 (.22--.50) & 100 & 99.7 & 8 & 71 & 31 & 100 & 100 & -- \\
 &  & TTM-r3, 512 days & .70 & .079 (.051--.12) & .40 (.22--.71) & 99.9 & 99 & 2 & 49 & 17 & 100 & 99.6 & -- \\
 &  & Toto-2.0-4M & .71 & .072 (.051--.11) & .48 (.30--.76) & 99 & 99 & 3 & 28 & 10 & 99.8 & 99.7 & 15 \\
 &  & Toto-2.0-22M & .72 & .070 (.049--.10) & .51 (.29--.88) & 99 & 99 & 4 & 32 & 13 & 100 & 99.9 & 15 \\
 &  & Toto-2.0-313M & .73 & .076 (.053--.12) & .58 (.27--1.10) & 99.6 & 98 & 4 & 34 & 16 & 99.7 & 99 & 13 \\
 &  & Toto-2.0-1B & .74 & .080 (.055--.12) & .55 (.26--1.04) & 99.6 & 98 & 4 & 33 & 17 & 99.8 & 98 & 13 \\
 &  & Chronos-2 & .62 & .058 (.034--.093) & .32 (.14--.59) & 98 & 99 & 14 & 85 & 71 & 100 & 100 & 6 \\
 &  & TimesFM-2.5 & .61 & .089 (.050--.15) & .45 (.21--.81) & 99 & 99 & 11 & 73 & 54 & 100 & 100 & 11 \\
\addlinespace[2pt]
 & 90 days & TTM-r3, 90 days & .93 & .026 (.015--.042) & .28 (.18--.39) & 100 & 99.6 & 0 & 28 & 6 & 100 & 100 & -- \\
 &  & TTM-r3, 512 days & .82 & .038 (.021--.064) & .30 (.16--.54) & 100 & 99.9 & 1 & 7 & 3 & 100 & 100 & -- \\
 &  & Toto-2.0-4M & .90 & .038 (.016--.079) & .31 (.22--.49) & 100 & 99 & 1 & 4 & 2 & 100 & 90 & 16 \\
 &  & Toto-2.0-22M & .85 & .033 (.015--.069) & .27 (.19--.43) & 100 & 99 & 1 & 6 & 3 & 100 & 100 & 17 \\
 &  & Toto-2.0-313M & .85 & .039 (.019--.090) & .21 (.13--.36) & 100 & 99.6 & 1 & 8 & 3 & 100 & 100 & 15 \\
 &  & Toto-2.0-1B & .83 & .039 (.019--.079) & .21 (.11--.37) & 100 & 99.7 & 1 & 8 & 4 & 100 & 100 & 15 \\
 &  & Chronos-2 & .90 & .020 (.010--.040) & .16 (.074--.30) & 100 & 99.7 & 2 & 60 & 25 & 100 & 100 & 6 \\
 &  & TimesFM-2.5 & .87 & .034 (.016--.070) & .22 (.10--.39) & 100 & 99.6 & 2 & 34 & 14 & 100 & 100 & 11 \\
\midrule
Solar & 1 year & TTM-r3, 90 days & .69 & .081 (.063--.11) & .46 (.34--.62) & 99 & 99.6 & 21 & 66 & 32 & 100 & 100 & -- \\
 &  & TTM-r3, 512 days & .79 & .15 (.074--.27) & .45 (.32--.64) & 95 & 98 & 84 & 98 & 96 & 100 & 100 & -- \\
 &  & Toto-2.0-4M & .71 & .15 (.090--.26) & .49 (.36--.66) & 97 & 98 & 46 & 87 & 75 & 100 & 99.9 & 7 \\
 &  & Toto-2.0-22M & .80 & .21 (.091--.44) & .55 (.44--.69) & 97 & 98 & 66 & 96 & 86 & 100 & 100 & 7 \\
 &  & Toto-2.0-313M & .81 & .29 (.13--.59) & .63 (.46--.80) & 95 & 98 & 74 & 98 & 92 & 100 & 99.9 & 8 \\
 &  & Toto-2.0-1B & .82 & .27 (.13--.53) & .62 (.47--.81) & 96 & 99 & 81 & 99 & 97 & 100 & 100 & 7 \\
 &  & Chronos-2 & .84 & .30 (.15--.51) & .67 (.49--.84) & 92 & 97 & 89 & 99 & 98 & 100 & 100 & 4 \\
 &  & TimesFM-2.5 & .81 & .24 (.12--.42) & .67 (.46--.91) & 94 & 97 & 90 & 100 & 99 & 100 & 100 & 4 \\
\addlinespace[2pt]
 & 90 days & TTM-r3, 90 days & 1.19 & .047 (.031--.070) & .29 (.20--.40) & 100 & 100 & 3 & 21 & 8 & 100 & 100 & -- \\
 &  & TTM-r3, 512 days & 1.03 & .062 (.040--.10) & .28 (.14--.55) & 99.6 & 99 & 32 & 85 & 58 & 100 & 99.9 & -- \\
 &  & Toto-2.0-4M & 1.07 & .074 (.045--.12) & .35 (.22--.56) & 100 & 100 & 15 & 37 & 11 & 100 & 100 & 12 \\
 &  & Toto-2.0-22M & 1.17 & .082 (.046--.15) & .43 (.27--.66) & 99 & 99.9 & 21 & 55 & 19 & 100 & 100 & 13 \\
 &  & Toto-2.0-313M & 1.15 & .12 (.068--.21) & .46 (.24--.81) & 98 & 99.7 & 24 & 56 & 23 & 100 & 100 & 14 \\
 &  & Toto-2.0-1B & 1.09 & .11 (.056--.22) & .45 (.22--.89) & 99.6 & 99.6 & 27 & 71 & 33 & 100 & 100 & 13 \\
 &  & Chronos-2 & 1.19 & .11 (.065--.20) & .54 (.27--1.04) & 98 & 99 & 34 & 89 & 49 & 100 & 100 & 8 \\
 &  & TimesFM-2.5 & .96 & .15 (.095--.26) & .41 (.20--.81) & 99 & 99 & 30 & 75 & 43 & 100 & 100 & 8 \\
\bottomrule
\end{tabular}
\end{table}

\begin{figure}[!ht]
\centering
\includegraphics[width=\textwidth]{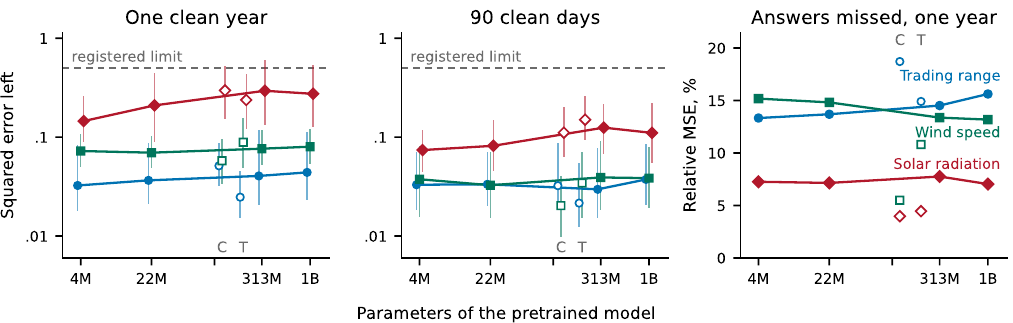}
\caption{Size of the pretrained model and what its student makes of it. Left and middle: squared error left by the network student (window test $=1$) with 95\% intervals, from one-year and from 90-day windows; right: mean squared imitation error divided by the mean square of the answers in score units (one-year windows). Lines join the four sizes of Toto-2.0 (4M from the first registered test); C: Chronos-2, T: TimesFM-2.5; dashed: the limit that was set for the interval of all models of a test together.}
\label{fig:large}
\end{figure}

\textbf{Large models (test 11).} The same test was registered for five models of 22 million to one billion parameters, using the same panels, baselines, windows and network criteria as test 9. The linear criteria were added before the large-model runs. The three domains were known to us when it was judged. It was run on one consumer graphics card (8.3 hours for the five models, with all students): all 24 conditions of the network and all 21 of the linear student were met (Table~\ref{tab:models}). We explicitly set the TimesFM-2.5 context length to the registered 512 days to avoid including zero padding in normalization. We ran one window again on the processor of another machine (Toto-2.0 with 22 million parameters, trading range, 2006): .161 of the squared error is left for the year and .109 for 90 days, against .161 and .109.
The student's relative mean squared imitation error is 13\% for Toto-2.0 with four million parameters and 13\% with one billion (mean of domains and lengths; Figure~\ref{fig:large}). On solar radiation over a year more error is left with the larger models, the registered limit of $.5$ was met with an interval up to .494, and the intervals hold in only 92\% for Chronos-2. We do not know the reason. It is not the share of the answers that is missed, and hardly memory, since Toto-2.0, by its report trained on other data, shows it too.

\textbf{How wide the intervals are} (Table~\ref{tab:widths}; computed after the tests). For wind and trading range over 90 days even the intervals of the network are wider than the gaps, so most gaps stay open there. The last two columns say by how much all intervals of a row could have been narrower. We see no way to know it beforehand: the factor differs between domains and lengths by more than a factor of two, on rivers and traffic it is above one, and the coverage in the worst single window falls to 62\% on traffic. A place, a window and a model make one case, but places fail together, so that a nominal 95\% for each case needs slack against a bad window.

\begin{table}[!ht]
\caption{How wide the intervals are. Root mean squares over places, windows, models, baselines and horizons for each domain. Window: the registered block-variance interval for the window estimate. Usual: the interval of the window test that takes the days of the window as its sample. Lowest: coverage of the network student in the worst single window of a model. Factor: number by which all half-widths of the row could be multiplied so that just 95\% of the intervals hold.}
\label{tab:widths}
\vskip 0.08in
\centering
\footnotesize
\setlength{\tabcolsep}{3.6pt}
\begin{tabular}{llccccccccccc}
\toprule
 & & Size of & \multicolumn{3}{c}{Half-width of the interval} & \multicolumn{5}{c}{Intervals that hold, \%} & \multicolumn{2}{c}{Factor for 95\%} \\
Domain & Window & the gaps & window & network & linear & usual & window & network & linear & lowest & network & linear \\
\midrule
\multicolumn{13}{l}{\emph{Domains on which the algorithm was built}} \\
Electricity prices & 1 year & .0404 & .1207 & .0289 & .0679 & 90 & 99 & 97 & 99 & 92 & .90 & .84 \\
 & 90 days & .0404 & .2087 & .0450 & .1182 & 80 & 83 & 97 & 99 & 92 & .84 & .79 \\
Electricity load & 1 year & .0080 & .0069 & .0011 & .0033 & 95 & 99 & 98 & 99.7 & 97 & .81 & .57 \\
 & 90 days & .0080 & .0155 & .0022 & .0072 & 89 & 99 & 100 & 100 & 100 & .56 & .51 \\
River flow & 1 year & .0357 & .0483 & .0145 & .0297 & 91 & 97 & 95 & 98 & 83 & .98 & .92 \\
 & 90 days & .0357 & .1009 & .0343 & .0754 & 69 & 89 & 91 & 97 & 83 & 1.18 & .92 \\
Road traffic & 1 year & .0106 & .0092 & .0010 & .0023 & 59 & 99.8 & 93 & 94 & 62 & 1.12 & 1.04 \\
 & 90 days & .0106 & .0127 & .0021 & .0045 & 83 & 99.9 & 100 & 100 & 100 & .58 & .57 \\
\midrule
\multicolumn{13}{l}{\emph{First registered test}} \\
Trading range & 1 year & .0027 & .0121 & .0032 & .0058 & 87 & 99 & 99.9 & 99 & 99 & .48 & .70 \\
 & 90 days & .0027 & .0183 & .0049 & .0088 & 84 & 97 & 99.9 & 99 & 99 & .55 & .74 \\
Wind speed & 1 year & .0060 & .0139 & .0041 & .0079 & 95 & 99.8 & 99.8 & 99 & 97 & .54 & .65 \\
 & 90 days & .0060 & .0283 & .0087 & .0160 & 91 & 99 & 100 & 99 & 100 & .39 & .58 \\
Solar radiation & 1 year & .0125 & .0106 & .0028 & .0064 & 98 & 99 & 97 & 99 & 92 & .85 & .82 \\
 & 90 days & .0125 & .0255 & .0091 & .0172 & 92 & 98 & 99.9 & 99.7 & 99 & .61 & .65 \\
\bottomrule
\end{tabular}
\end{table}

\textbf{The mean of many places (tests 15 and 17).} In the ninth test the intervals for the mean of all places failed on solar radiation over a year: neighboring cells of a grid move together, so a student that has seen three quarters of the cells of a region is not new to the rest. When we hold out one of four groups of places throughout the window, the error of the mean falls from .45 to .12 of that of the window test, and 99\% of the intervals hold in place of 68\% (Table~\ref{tab:places}). For single places the change costs a little: .18 in place of .12. So the rule depends on the question, as line~1 of Algorithm~\ref{alg:main} says. This was found after the test. We registered it as a further one, with two models that had not been run on these domains (TTM-r2 and Chronos-Bolt tiny) and window years that the ninth test had not used. Conditions, for each domain and length: at least 90\% of the intervals hold; at most $.3$ of the squared error is left; at least 95\% of the verdicts are right and there are more of them than from the window; and on solar radiation a smaller error than with series held out. All 20 were met. With series held out 65\% hold on solar radiation over a year, and .43 of the error is left. Test 17 applies the same rule to the five large models and the same six windows per domain as test 11. Annual solar coverage rises from 44.2\% to 96.7\%, with relative squared error falling from .991 to .3072. Test 17 meets 18 of 20 conditions. Both exceptions concern annual solar radiation. Relative squared error exceeds the $.30$ cutoff. Both the window and student already settle 100\% of the gaps, so the student cannot settle strictly more. All student verdicts have the correct sign in all six cells.

\begin{table}[!ht]
\caption{The mean over all places of a domain, with partial students that leave out a quarter of the series of every place, or whole places. Squared error, window test $=1$; share of the 95\% intervals that hold; share of the gaps that are settled, by the window and by the network student (with places held out where it was run), and settled rightly. A case is one window and one model. Tests 11 and 17 use the same five models and windows. The two holdout rules are compared on these matched cases.}
\label{tab:places}
\vskip 0.08in
\centering
\footnotesize
\setlength{\tabcolsep}{2.9pt}
\begin{tabular}{lllccccccccc}
\toprule
 & & & & & \multicolumn{2}{c}{Series held out} & \multicolumn{2}{c}{Places held out} & \multicolumn{2}{c}{Settled, \%} & Right, \% \\
Runs & Domain & Window & Cases & Anchors & error & hold, \% & error & hold, \% & window & student & student \\
\midrule
After the first test & Solar radiation & 1 year & 18 & 1.21 & .45 & 68 & .12 & 99 & 81 & 93 & 100 \\
 &  & 90 days & 18 & .81 & .22 & 100 & .075 & 100 & 60 & 74 & 100 \\
 & Electricity prices & 1 year & 2 & .077 & .016 & 100 & .012 & 100 & 21 & 95 & 100 \\
 &  & 90 days & 2 & .40 & .003 & 100 & .006 & 100 & 34 & 75 & 100 \\
 & Electricity load & 1 year & 2 & .32 & .023 & 100 & .021 & 100 & 91 & 96 & 100 \\
 &  & 90 days & 2 & 1.08 & .002 & 100 & .003 & 100 & 61 & 93 & 100 \\
 & River flow & 1 year & 2 & 2.33 & .20 & 94 & .20 & 100 & 60 & 85 & 100 \\
 &  & 90 days & 2 & .92 & .027 & 100 & .044 & 100 & 25 & 28 & 100 \\
\midrule
Test 15 & Trading range & 1 year & 12 & .89 & -- & -- & .008 & 100 & 0 & 65 & 100 \\
 &  & 90 days & 12 & 1.16 & -- & -- & .017 & 100 & 0 & 49 & 100 \\
 & Wind speed & 1 year & 12 & .92 & -- & -- & .12 & 100 & 88 & 99 & 100 \\
 &  & 90 days & 12 & .71 & -- & -- & .14 & 99 & 24 & 91 & 100 \\
 & Solar radiation & 1 year & 12 & .88 & .43 & 65 & .12 & 100 & 97 & 100 & 100 \\
 &  & 90 days & 12 & .60 & .10 & 100 & .045 & 100 & 71 & 73 & 100 \\
\midrule
Test 9 & Trading range & 1 year & 18 & .82 & .010 & 100 & -- & -- & 2 & 64 & 100 \\
 &  & 90 days & 18 & .53 & .007 & 100 & -- & -- & 2 & 49 & 100 \\
 & Wind speed & 1 year & 18 & .81 & .15 & 100 & -- & -- & 51 & 85 & 100 \\
 &  & 90 days & 18 & .92 & .086 & 100 & -- & -- & 6 & 68 & 100 \\
 & Solar radiation & 1 year & 18 & 1.21 & .45 & 68 & -- & -- & 81 & 94 & 100 \\
 &  & 90 days & 18 & .81 & .22 & 100 & -- & -- & 61 & 76 & 100 \\
\midrule
Tests 11 and 17 & Trading range & 1 year & 30 & .83 & .017 & 100 & .017 & 100 & 0 & 34 & 100 \\
 &  & 90 days & 30 & .48 & .010 & 100 & .011 & 100 & 0 & 19 & 100 \\
 & Wind speed & 1 year & 30 & .75 & .25 & 96 & .074 & 100 & 46 & 87 & 100 \\
 &  & 90 days & 30 & .85 & .13 & 100 & .196 & 100 & 10 & 58 & 100 \\
 & Solar radiation & 1 year & 30 & 1.68 & .99 & 44 & .307 & 96.7 & 100 & 100 & 100 \\
 &  & 90 days & 30 & .79 & .53 & 100 & .237 & 100 & 96 & 99.8 & 100 \\
\bottomrule
\end{tabular}
\end{table}

\textbf{Two pretrained models (test 12).} The estimate for $f$ and $g$ is $\overline{s(S_f)-s(S_g)}_R+\overline{[s(f)-s(S_{f-})]-[s(g)-s(S_{g-})]}_W$, and its variance is taken to be the sum of the two variances. Conditions, for each domain and length: the whole 95\% interval of the squared error left below one; at least 90\% of the intervals hold; the better model is named at least as often as by the window test. 17 of 18 were met; missed: the order on solar radiation over a year, 98\% against 99\% (Table~\ref{tab:pairs}).

\begin{table}[!ht]
\caption{Two pretrained models against each other: the three pairs of the first registered test. Order: the better of the two is named (places and horizons). Lost: gap given away by naming the wrong one, in \% of the mean gap. Settled: gaps called different from zero, the window estimate with the registered interval. $\ast$: condition missed.}
\label{tab:pairs}
\vskip 0.08in
\centering
\footnotesize
\setlength{\tabcolsep}{3.4pt}
\begin{tabular}{llcccccccccc}
\toprule
 & & \multicolumn{2}{c}{Squared error left} & Hold, \% & \multicolumn{2}{c}{Order, \%} & \multicolumn{2}{c}{Lost, \%} & \multicolumn{2}{c}{Settled, \%} & Right, \% \\
Domain & Window & anchors & students & students & window & students & window & students & window & students & students \\
\midrule
Trading range & 1 year & .95 & .16 (.10--.30) & 99.9 & 81 & 91 & 13 & 2 & 2 & 13 & 100 \\
 & 90 days & .89 & .081 (.037--.23) & 99.9 & 60 & 84 & 38 & 6 & 2 & 4 & 100 \\
Wind speed & 1 year & .96 & .18 (.13--.28) & 100 & 91 & 94 & 2 & 1 & 17 & 52 & 100 \\
 & 90 days & 1.05 & .10 (.053--.19) & 100 & 84 & 91 & 8 & 2 & 1 & 8 & 100 \\
Solar radiation & 1 year & .95 & .30 (.23--.39) & 99.8 & 99 & 98\rlap{$^{\ast}$} & 0 & 0 & 77 & 91 & 100 \\
 & 90 days & 1.06 & .18 (.13--.23) & 100 & 95 & 97 & 3 & 0 & 5 & 42 & 100 \\
\bottomrule
\end{tabular}
\end{table}

\textbf{An alarm that we tried first (test 10).} When the first networks with planted hindsight had shown that the network student carries some of it, we added a \emph{witness}. Let $a_W$ be the student's own gap to the baselines in the window and $a_1,\dots,a_B$ its gaps in the other blocks of the record. If $z=(a_W-\bar a)/(\mathrm{sd}(a)\sqrt{1+1/B})$ is below the 5\% quantile of $t_{B-1}$, the student does worse where the model cannot have looked, and an alarm is given. On networks trained on the test years 8 of 9 conditions were met; missed: 6.4\% of the gaps of trading range were called with the wrong sign, 5\% allowed. The witness sees hindsight that is large against the difference between years, and weaker hindsight can still turn verdicts. This failure is why the linear student was added.

\textbf{The linear student (tests 13, 14).} For the planted and tuned models, the split excludes forecast origins in the window or scored block and within 14 calendar days on either side. Contexts can overlap across splits, as can boundary targets at trading-day horizons. Part A plants hindsight in five new networks: road traffic (window 2014) and electricity load (2020), where none had been trained before, and trading range (2018), wind (2018) and solar (2019) with networks of width 64 in place of 512, whose memory is smoother and harder to keep out. Conditions, for each domain: at least 90\% of the 95\% intervals contain the block-refit gap, and at most 5\% of the settled gaps have the wrong sign. Eight of ten were met (Table~\ref{tab:leakall}). Road traffic missed both. The program takes every $n$th day of the record so that a fixed number of rows is not exceeded; for road traffic $n$ came out as seven, and in each place the record held one weekday only. With the clean year cut to the same weekday, and nothing else changed, 92.2\% of the intervals hold and 0.6\% of the settled gaps are wrong. The missed conditions stay missed. Test~14, committed before any of its networks was trained, repeats this part with every eighth day; both conditions were met. The lowest share of intervals that hold for a single stage of a network is 17\% (road traffic, test 13). Part B makes linear students for the nine pairs of model and domain of the ninth test, with the conditions: the whole interval of the squared error left below one; at least 90\% of the intervals hold; at most 5\% of the settled gaps have the wrong sign; from one-year windows more gaps are settled than by the window alone. All 21 were met.

\begin{table}[!ht]
\caption{Models that have seen the test years, judged from one held-out year: all test sets. Small networks were kept after 2, 6, 20 and 60 passes over the outcomes, released models after 1, 3 and 9. Columns as in Table~\ref{tab:leak}; settled: gaps with a verdict; error left: network / linear student, window test $=1$. Each registered test was judged once; $\ast$: condition missed.}
\label{tab:leakall}
\vskip 0.08in
\centering
\footnotesize
\setlength{\tabcolsep}{5pt}
\begin{tabular}{lcccccccc}
\toprule
 & Backtest & \multicolumn{2}{c}{Network student} & \multicolumn{2}{c}{Linear student} & \multicolumn{2}{c}{Settled, \%} & Error left, \\
Domain & wrong, \% & hold, \% & wrong, \% & hold, \% & wrong, \% & window & linear & network / linear \\
\midrule
\multicolumn{9}{l}{\emph{Networks known when the linear student was added, four stages each}} \\
Electricity prices & 86 & 0 & 80 & 98.6 & 0.7 & 10 & 7.1 & 18.2 / 1.5 \\
River flow & 19 & 28 & 5.6 & 98.9 & 0.1 & 26 & 43 & .79 / .15 \\
Trading range & 81 & 63 & 11 & 100 & 0 & 45 & 44 & 8.4 / .52 \\
Wind speed & 88 & 52 & 14 & 100 & 0 & 52 & 60 & 11.6 / .75 \\
Solar radiation & 58 & 49 & 5.3 & 99.6 & 0.0 & 26 & 35 & 5.5 / .75 \\
\midrule
\multicolumn{9}{l}{\emph{Registered test: new networks, four stages each}} \\
Electricity load & 90 & 1.0 & 85 & 98.4 & 1.9 & 15 & 16 & 18.8 / .86 \\
Road traffic & 1.0 & 64 & 0.7 & 42\rlap{$^{\ast}$} & 48\rlap{$^{\ast}$} & 31 & 30 & .016 / .32 \\
Trading range & 52 & 57 & 19 & 100 & 0 & 0.2 & 6.6 & 1.8 / .058 \\
Wind speed & 55 & 26 & 28 & 98.7 & 0 & 4.3 & 15 & 7.5 / .95 \\
Solar radiation & 13 & 21 & 5.6 & 99.8 & 0 & 8.9 & 25 & 1.5 / .44 \\
\midrule
\multicolumn{9}{l}{\emph{Registered repeat, record of all weekdays}} \\
Road traffic & 6.3 & 29 & 0.4 & 100 & 0 & 18 & 36 & 1.2 / .23 \\
\midrule
\multicolumn{9}{l}{\emph{Registered test: Toto-2.0 and Chronos-Bolt tuned on the test years, three stages each}} \\
Electricity load & 56 & 41 & 42 & 99.7 & 0.1 & 5.6 & 17 & 4.9 / .53 \\
Road traffic & 1.1 & 81 & 0.3 & 100 & 0 & 9.7 & 51 & .28 / .10 \\
Trading range & 33 & 60 & 12 & 94.6 & 2.1 & 11 & 18 & .30 / .12 \\
Wind speed & 45 & 89 & 1.6 & 100 & 0 & 5.5 & 10 & 2.2 / .74 \\
Solar radiation & 7.0 & 94.3 & 0.6 & 100 & 0 & 15 & 28 & .33 / .49 \\
\bottomrule
\end{tabular}
\end{table}

\textbf{Released models tuned on the test years (test 16).} All weights of Toto-2.0 (4.1 million) and Chronos-Bolt tiny (8.7 million) were tuned on the outcomes of the record, excluding forecast origins in the window year and a fortnight on both sides, using absolute error of the median at the eight horizons, AdamW, learning rate $3\cdot10^{-4}$, batches of 256, contexts of 128 days, at most 100{,}000 rows, kept after 1, 3 and 9 passes. The reference gap uses the same recipe, started from the same released weights and run again five times without the block of years that is scored. One window year for each model and domain was drawn by lot from the years that no earlier test had used. Conditions: as in part A above for each of the five domains, over both models and all stages; the same two for Chronos-Bolt after nine passes alone; and a squared error below that of the window test on the mean of the domains. All 13 were met. The lowest share of intervals that hold for a single model and stage is 82\% (Chronos-Bolt tiny, trading range, 1 pass).

\textbf{The rivals of Table~\ref{tab:rivals}} were evaluated on the files of the ninth test after it was judged. The student that is \emph{taught the outcomes} has the inputs, the window and the correction of the algorithm, and the outcomes of the window as targets in place of the answers of $f$; there are no backward questions, since they have no outcomes that may be used. Partial students are held out by blocks of four weeks and learn from no day within a fortnight of them. The best coefficient is computed from the truth, one for each domain and length over all windows, places, baselines and models. Table~\ref{tab:rivals} shows the linear map. The network of the algorithm, taught the same, multiplies the squared error by 5.9 to 29, and leaves .89 to 1.00 of it with the best coefficient. With series held out, as the algorithm does for answers, it is worse still (52 to 868 times): the series of a place share the shocks of a day, so that a student which was taught some of them knows how the day went for the others. To \emph{score a model backwards}, the panels were reversed in time, the eight ridge baselines were refitted on the reversed record by the same program, and $f$ was asked about every eighth to fifteenth day of it; the estimate is the mean gap over the years of that record. It names the wrong sign for 5 to 13\% of the gaps, the network student for 2 to 7\% and the linear one for 4 to 16\% (one year). On the four development domains (TTM-r2, series held out) the squared error becomes 19 to 236 times that of the window test over a year, and .72 to 1.00 of it is left with the best coefficient.

\section{Anchored Evaluation, the Rival from Our Own Earlier Work}
\label{app:anchored}

The strongest rival in our registered tests is the method that we had built before. It needs no answers of the model and no training, only daily scores. The scores of baselines with long records are used as control variates, \emph{anchors}, for the luck of the window.

\textbf{Definition.} Let $A_t\in\mathbb{R}^q$ be the scores of the $q$ anchors on day $t$ and $d_t=s_t(f)-s_t(b)$ the daily gap. Write $d_t=\ell^{\top}A_t+e_t$ with $\ell=w_f-w_b$, where $w_m$ are the loadings of model $m$ on the anchors (a unit vector if $m$ is an anchor). The first part is measured on the record, the rest in the window:
\begin{equation}
\hat\theta_{\mathrm{anch}}=\ell^{\top}\bar A_R+\bar e_W=\bar d_W+\ell^{\top}(\bar A_R-\bar A_W),\qquad v=\widehat{\mathrm{Var}}(\bar e_W)+\ell^{\top}\widehat{\mathrm{Var}}(\bar A_R)\,\ell ,
\label{eq:anchored}
\end{equation}
both variances by \citet{neweywest1987}. What counts for a mean is how models move together over long spells, so we approximate the linear projection using long-run comovement \citep{mullerwatson2018}. A window holds too few long spells to estimate it for one task (a place and a horizon). We use, for task $k$ of $n$, $S_k=D_k+M_k+\frac1n\sum_j(D_j+M_j)$, where $D_k$ is the covariance matrix of the daily scores and $M_k$ that of their moving averages over a twelfth of the window, each divided by its trace over the anchors, and ridge regression toward equal weights,
\begin{equation}
w_m=(S_{AA}+rI)^{-1}\bigl(S_{Am}+\tfrac rq\mathbf 1\bigr),\qquad r=\tfrac{\lambda}{q}\,\mathrm{tr}\,S_{AA},\quad\lambda=.01 .
\label{eq:ridge}
\end{equation}
In this paper the anchors are the 16 baselines, and no setting was changed for it.

\textbf{What it gains.} If the rest is unrelated to the anchors over long spells, $\mathrm{Var}(\hat\theta_{\mathrm{anch}})/\mathrm{Var}(\bar d_W)\approx 1-R^2$ for a long record, where $R^2$ is the share of the variance of the gap that the anchors explain. For new models that are fitted to the domain this share is large, and the method passed its last registered test on river flow (.48 of the squared error of a one-year window left, 95\% interval .42--.56; 99.1\% of the verdicts right). On road traffic it left .29 (.18--.51) with 98.7\% right, but missed the condition that the announced share $1-R^2$ is within .10 of the realized one (.12). The comparison illustrates why we include long-run movements when estimating the loadings.

\textbf{Why it is not enough here.} A pretrained model does not have its good and bad years together with models that are fitted to the domain. On river flow .86 (.76--1.00) of the squared error was left for pretrained models, on road traffic .46 (.29--.70), and in the tests of this paper between .63 to 1.12. This motivates learning a surrogate specifically to imitate $f$.

\textbf{The first five tests} of Table~\ref{tab:all} belong to a still earlier question, how to compare models that rank stocks by their future returns after one test year. The first learned the daily difference of two models from features of the day and ran it through a long history; the second shrank the lead of a winner by a factor calibrated on another market; the third and fourth used one year in several markets. All missed conditions, and we make no claim from them. The fifth was the first form of \eqref{eq:anchored}, on stock markets.

\section{All Tests That We Registered}
\label{app:all}

Table~\ref{tab:all} lists every test of a method that was registered in the course of this work, in order, whether it was passed or not. Times are those of the commits. Each was judged once, and none was repeated under the same number.

Three other registrations test no method and are not in the table. Four hypotheses on how little one test year says about models of stock returns were registered on 22 December and all held; they were the reason to look for a method. Two comparisons of published stock models, registered on 22 and 23 December, were never run, because the work had turned to other domains.

\begin{table}[!ht]
\caption{All registered tests of a method, in the order of registration (December 2026, UTC). Conditions: those that were fixed beforehand and met; for tests 6 to 8 the deciding ones.}
\label{tab:all}
\vskip 0.08in
\centering
\footnotesize
\setlength{\tabcolsep}{4pt}
\begin{tabular}{rlp{2.8in}llp{1.5in}}
\toprule
No. & Registered & What was tested & Conditions & Passed & Remark \\
\midrule
\multicolumn{6}{l}{\emph{Earlier methods}} \\
1 & Dec 23, 02:03 & Gap of two models learned from features; Chinese stocks & 1 of 3 & no & dropped \\
2 & Dec 23, 02:10 & Lead of the winner shrunk by a fixed factor; US stocks & 2 of 3 & no & dropped \\
3 & Dec 23, 06:19 & One test year in several stock markets & 4 of 6 & no & not claimed \\
4 & Dec 23, 08:23 & Verdict from that year, constants from a library of models & 2 of 5 & no & 80\% right, 95\% needed \\
5 & Dec 23, 11:22 & Anchored evaluation, first form; stock markets & 4 of 5 & in part & three deciding ones met \\
6 & Dec 23, 15:25 & The same, weights from days; prices, load, temperature & 6 of 9 & no & met on temperature only \\
7 & Dec 23, 15:47 & The same with a wider library & 8 of 9 & in part & announced gain off (load) \\
8 & Dec 23, 23:22 & The same, final form (Appendix~\ref{app:anchored}); traffic, rivers & 5 of 6 & in part & announced gain off (traffic) \\
\midrule
\multicolumn{6}{l}{\emph{Distill, then backtest}} \\
9 & Dec 25, 05:53 & Network student, three models; trading range, wind, solar & 24 of 24 & yes & Table~\ref{tab:main} \\
10 & Dec 25, 06:24 & Alarm for planted hindsight (``witness'') & 8 of 9 & no & 6.4\% wrong, 5\% allowed \\
11 & Dec 25, 07:06 & Both students, five models with 22M to 1B parameters & 45 of 45 & yes & Tables~\ref{tab:main}, \ref{tab:models} \\
12 & Dec 25, 08:55 & Two pretrained models against each other & 17 of 18 & in part & order on solar: 98\%, not 99\% \\
13 & Dec 25, 09:51 & Linear student: A, planted hindsight; B, models of test 9 & 29 of 31 & in part & traffic missed; Table~\ref{tab:leakall} \\
14 & Dec 25, 12:43 & Road traffic of 13 again, with all weekdays in the record & 2 of 2 & yes & Table~\ref{tab:leakall} \\
15 & Dec 25, 22:28 & Mean of many places, whole places held out & 20 of 20 & yes & Table~\ref{tab:places} \\
16 & Dec 26, 07:34 & Two released models tuned on the test years & 13 of 13 & yes & Table~\ref{tab:leakall} \\
17 & Dec 26, 17:41 & Mean of many places with the five models of test 11 & 18 of 20 & in part & Table~\ref{tab:places} \\
\bottomrule
\end{tabular}
\end{table}

\end{document}